\pdfoutput=1
\documentclass{article}

\usepackage{microtype}
\usepackage{graphicx}
\usepackage{subcaption}
\usepackage{booktabs}
\usepackage{multirow}
\usepackage{array}
\usepackage{enumitem}
\usepackage{placeins}
\usepackage{hyperref}
\usepackage{xurl}

\usepackage[preprint]{icml2027}
\usepackage{amsmath}
\usepackage{amssymb}
\usepackage{mathtools}
\usepackage{amsthm}
\usepackage{colortbl}
\usepackage{stfloats}
\usepackage[capitalize,noabbrev]{cleveref}

\newcommand{\safefig}[2]{\includegraphics[width=#1]{#2}}

\definecolor{cblue}{HTML}{0072B2}
\definecolor{cteal}{HTML}{009E73}
\definecolor{corange}{HTML}{E69F00}
\definecolor{cred}{HTML}{D55E00}
\definecolor{cgray}{HTML}{5C646B}

\newcommand{\E}{\mathbb{E}}
\newcommand{\Var}{\operatorname{Var}}

\theoremstyle{plain}

\theoremstyle{definition}

\icmltitlerunning{Bits Are Cheap, Dimensions Are Not}

\setlist{nosep,leftmargin=1.2em,topsep=2pt,itemsep=1.5pt}
\begin{document}

\twocolumn[
  \icmltitle{Bits Are Cheap, Dimensions Are Not:\texorpdfstring{\\}{ }Compression Hurts Language Models by Erasing Their Own Signal}

  \begin{icmlauthorlist}
    \icmlauthor{Yingwei Song}{ua}
    \icmlauthor{Kelly Peng}{}
    \icmlauthor{Huanrui Yang}{ua}
  \end{icmlauthorlist}

  \icmlaffiliation{ua}{University of Arizona}
  \icmlcorrespondingauthor{Yingwei Song}{yingwei@arizona.edu}
  \icmlcorrespondingauthor{Huanrui Yang}{huanruiyang@arizona.edu}

  \icmlkeywords{model compression, quantization, low-rank projection, KV cache, representation geometry, language models}

  \vskip 0.2in
]

\printAffiliationsAndNotice{}

\begin{abstract}
Compressing language-model representations, whether by quantization or dimensionality reduction, is standardly guided by mean squared error (MSE).
Yet MSE fails to predict functional harm: scaling up a 1-bit Lloyd--Max quantized hidden state increases MSE by 16\% while cutting output KL divergence by up to 48\%, and at matched per-token MSE, dropping principal components inflicts 5.5--11.7$\times$ more damage than random noise.
We show that compression error splits orthogonally into \emph{signal erasure} (attenuation of the token's own state, $-ax$) and \emph{uncorrelated noise} ($n$).
Language models tolerate noise far better than erasure, unifying precision and rank on one axis: 3-bit quantization is 3\% erasure, 1-bit is 36\%, and dropping a dimension is 100\%.
Across 23 compressors, five LLMs, three depths, and two domains (460 settings), a synthetic perturbation copying only subspace erasure and noise energy reproduces output KL within $1.5\times$ in 96\% of cases (vs.\ 36\% for error magnitude alone) and predicts scaling direction in 15/15 settings, with sparse autoencoders marking its boundary.
In gated MLPs, 76--91\% of this excess damage flows through the ${\sim}20\%$ of downstream neurons active per token, and the erasure penalty holds across 19 LLMs (0.4B--15B).
For sub-2-bit KV caches, penalizing dropped blocks and rescaling attenuated values raises pooled GSM8K and HumanEval accuracy from 28.3\% to 48.4\% at 1 bit and from 52.9\% to 63.0\% at 1.5 bits (vs.\ 67.5\% uncompressed).
\end{abstract}

\section{Introduction}
\label{sec:intro}

\begin{figure}[t]
  \centering
  \safefig{\columnwidth}{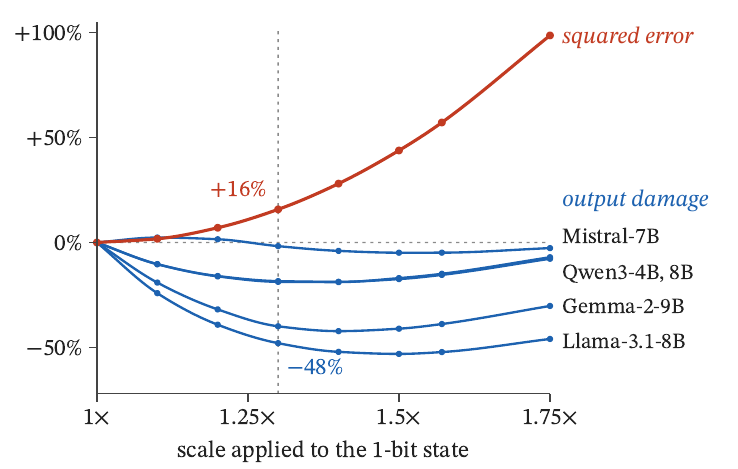}
  \caption{\textbf{Higher MSE can produce lower output damage.}
  Centered, RMS-normalized middle-layer states are quantized to 1 bit per dimension (Lloyd--Max after random rotation) and scaled by $g \ge 1$.
  Squared error rises monotonically ($+16\%$ at $1.3\times$), whereas output KL divergence drops on four of five LLMs (up to $-48\%$ on Llama-3.1-8B; Mistral-7B stays nearly flat, explained in \cref{sec:test}).}
  \label{fig:scale}
\end{figure}

Compressing the internal representations and key--value (KV) caches of language models relies on two primary levers: storing each coordinate with fewer \emph{bits} (quantization) or retaining fewer \emph{dimensions} (low-rank projection and sparsification).
Although developed in largely separate literatures \citep{liu2024kivi,ashkboos2024quarot,liu2024spinquant,ashkboos2024slicegpt,chang2024palu,wang2024svdllm}, both families are routinely calibrated and compared under the same surrogate criterion: mean squared reconstruction error (MSE) \citep{max1960quantizing,shoham1988efficient}.
Implicit in this practice is that equal MSE should yield comparable model degradation, and strictly larger MSE should degrade outputs further.

Two controlled experiments on a single transformer layer show that this assumption breaks down qualitatively.
First, take the centered, RMS-normalized hidden states of a middle layer, apply an MSE-optimal 1-bit Lloyd--Max quantizer, and multiply the reconstructed residuals by $1.3$.
Because the centroid quantizer already minimizes MSE, rescaling strictly increases squared error by 16\%.
Yet across four of five LLMs, the output distribution moves \emph{closer} to the uncompressed model, with KL divergence dropping by up to 48\% (\cref{fig:scale}).
Second, hold error magnitude fixed: project the same layer onto the principal components capturing 60\% of its variance, and compare against replacing that exact residual with random noise matched in energy on every token and in every subspace.
Although both perturbations have identical MSE at every token and subspace, dropping dimensions incurs $5.5$ to $11.7\times$ higher output KL.

Both anomalies arise from an orthogonal decomposition that squared error discards.
Within any subspace $k$, projecting the compressed state $\hat{x}_k$ onto the clean state $x_k$ splits the reconstruction into an attenuated copy of the token's own signal plus an uncorrelated remainder:
\begin{gather*}
\hat{x}_k = (1 - a_k)\,x_k + n_k, \\
\E\|\hat{x}_k - x_k\|^2 = a_k^2\,\E\|x_k\|^2 + \E\|n_k\|^2 .
\end{gather*}
We call $a_k$ \emph{signal erasure} and $n_k$ \emph{noise}.
MSE weights their energies equally, whereas language models penalize erasure far more severely than noise.
Because MSE-optimal quantizers shrink coordinates toward cell means, lowering precision introduces modest noise at 3--4 bits but growing erasure at 1--2 bits; rescaling a 1-bit state improves model output by trading costly erasure for benign noise, whereas dropping a dimension is pure erasure ($a=1$).
Quantization and dimensionality reduction thus occupy one continuum governed by the erased share of error, explaining why bits are cheap while dimensions are not (\cref{sec:split}).

If erasure and noise govern representation-compression damage, a compressor's internal mechanism should be replaceable by these two statistics alone, its excess damage should trace to a concrete architectural pathway, and avoiding erasure should substantially improve sub-2-bit compression.
We test all three predictions and make four contributions:
\begin{itemize}
  \item \textbf{A unified erasure--noise axis (\cref{sec:split}).}
  We formalize the subspace split, derive how centroid quantization, scaling, and projection map onto one axis parameterized by the erased error share, and show across 23 compressors that normalized KL rises systematically along it.
  \item \textbf{Strict compressor-replacement test and boundaries (\cref{sec:test}).}
  Replacing 23 compressors across five LLMs, three depths, and two domains (460 settings) with a synthetic perturbation matching only erasure and noise energy reproduces output KL within $1.5\times$ in \textbf{96\%} of cases (vs.\ \textbf{36\%} for error magnitude alone), predicts scaling direction in \textbf{15/15} pairs (including a $+48\%$ reversal in shallow Mistral-7B), and maps boundaries on nearest-token swaps and 15 Gemma Scope sparse autoencoders.
  \item \textbf{Mechanistic attribution to token-active MLP neurons (\cref{sec:gates}).}
  Restoring only the ${\sim}20\%$ of downstream gated-MLP neurons active for each token removes \textbf{76--91\%} of the excess erasure damage across five LLMs (beating matched-size controls), and the erasure penalty holds across \textbf{19 dense LLMs} (0.4B--15B).
  \item \textbf{Two zero-overhead rules for sub-2-bit KV caches (\cref{sec:rules}).}
  Penalizing dropped blocks and rescaling attenuated values raise pooled GSM8K and HumanEval accuracy across three LLMs (1{,}260 problems) from \textbf{28.3\% to 48.4\%} at 1 bit and from \textbf{52.9\% to 63.0\%} at 1.5 bits (vs.\ 67.5\% uncompressed), while additive single-layer costs rank 81 all-layer allocations ($\rho=0.82$ vs.\ $0.16$).
\end{itemize}

\section{Compression Erases and Adds Noise}
\label{sec:split}

\paragraph{The split.}
Let $x$ be the hidden state of a token, normalized to unit RMS and centered at the mean state, and let $\hat{x}$ be its compressed version.
Cut the space into subspaces $k$; we use ten blocks of principal components.
In each block, write the reconstruction as a scaled copy of the signal plus a remainder:
\begin{equation}
\label{eq:split}
\hat{x}_k = (1-a_k)\,x_k + n_k,
\qquad
1-a_k = \frac{\E\langle \hat{x}_k, x_k\rangle}{\E\|x_k\|^2}.
\end{equation}
The number $a_k$ is the \emph{erasure}: the share of the token's own signal that the compressor removes.
The remainder $n_k$ is uncorrelated with the signal, and we call it \emph{noise}.
The two parts add up to the squared error,
\begin{equation}
\label{eq:energy}
\E\|\hat{x}_k - x_k\|^2 = a_k^2\,\E\|x_k\|^2 + \E\|n_k\|^2 ,
\end{equation}
so squared error sees only their sum.

\paragraph{Why compressors erase.}
Projection is the extreme case.
A dropped direction has $a=1$ and no noise.
Quantizers erase as well.
The Lloyd--Max quantizer maps each value to the mean of its cell \citep{max1960quantizing,lloyd1982least}, and a mean carries less energy than the values it stands for.
If the quantizer leaves a relative error $D$, then
\begin{equation}
\label{eq:lloyd}
a = D, \qquad \E\|n\|^2 = D(1-D)\,\E\|x\|^2 ,
\end{equation}
and the erased share of its error is exactly $D$ (\cref{app:derivations}; cf.\ \citealp{lex2026bias}).
For Gaussian data this share is 3\% at 3 bits, 12\% at 2 bits and 36\% at 1 bit.
Fewer bits do not only make the error larger.
They change what kind of error it is.
A uniform grid, which rounds to the nearest level instead of to a mean, erases almost nothing; it pays with a larger error at the same bit rate.

\begin{figure}[t]
  \centering
  \safefig{\columnwidth}{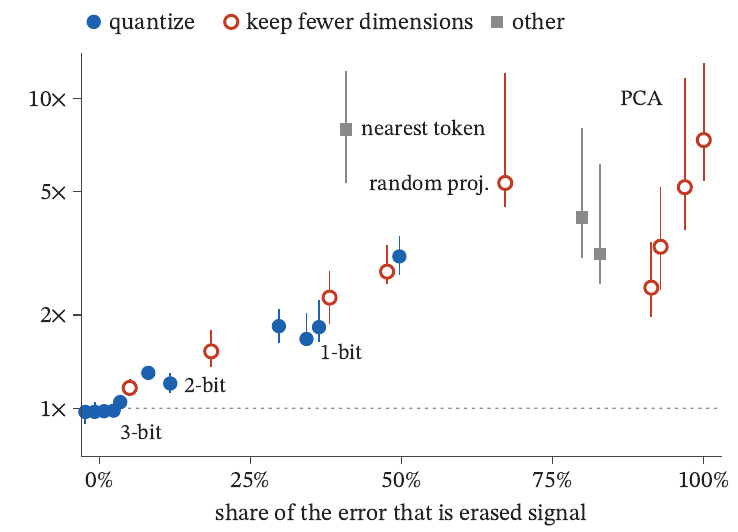}
  \caption{\textbf{Quantizing and dropping dimensions share one axis.}
  Damage of each compressor, relative to noise with the same energy on every token and in every subspace.
  Marks are medians over 20 settings (five models; three depths on prose and one on code), and lines span the middle half of them.
  Marks that would overlap are moved apart slightly.
  Damage grows with the erased share for quantizers and for methods that keep fewer dimensions alike.
  The nearest-token swap stands apart (\cref{sec:test}).}
  \label{fig:axis}
\end{figure}

\paragraph{One axis.}
\Cref{fig:axis} places 23 compressors by the erased share of their error.
Compressors that erase almost nothing hurt as much as pure noise of the same size, with a median ratio of 0.98.
Where erasure makes up more than 80\% of the error, the ratio rises to 4.8.
Quantizers and methods that keep fewer dimensions fall on the same trend: at an erased share near one half, product quantization and keeping the top 10\% of coordinates cost about the same.
This is the sense in which bits are cheap and dimensions are not.
At 3 or 4 bits a quantizer adds noise, which the model tolerates.
Dropping a dimension erases, which it does not---an asymmetry that carries directly to equal-bit budgets and multi-step generation (\cref{app:support}, \cref{tab:klt,tab:downstream}).

\paragraph{Resolving both anomalies.}
Scaling a quantized state by $g$ changes its erasure to $1-g(1-D)$ and its noise energy to $g^2D(1-D)$.
At 1 bit and $g=1.3$, the erased share drops from 36\% to 7\% while the total error rises by 16\%.
Output KL improves because scaling trades high-cost erasure for low-cost noise.
PCA is the opposite extreme: its error is almost pure erasure, making energy-matched noise far less harmful.

If a unit of erased energy costs $\kappa$ times as much as a unit of noise, the best scale is $g^\star = \kappa/(\kappa(1-D)+D)$ (cf.\ \citealp{guo2020scann,tepper2026gain}).
It equals $1$ when erasure and noise are penalized equally ($\kappa=1$) and approaches the unbiased scale $1/(1-D)$ as $\kappa \to \infty$.

\section{A Strict Test: Replace the Compressor}
\label{sec:test}

\begin{figure*}[t]
  \centering
  \safefig{\textwidth}{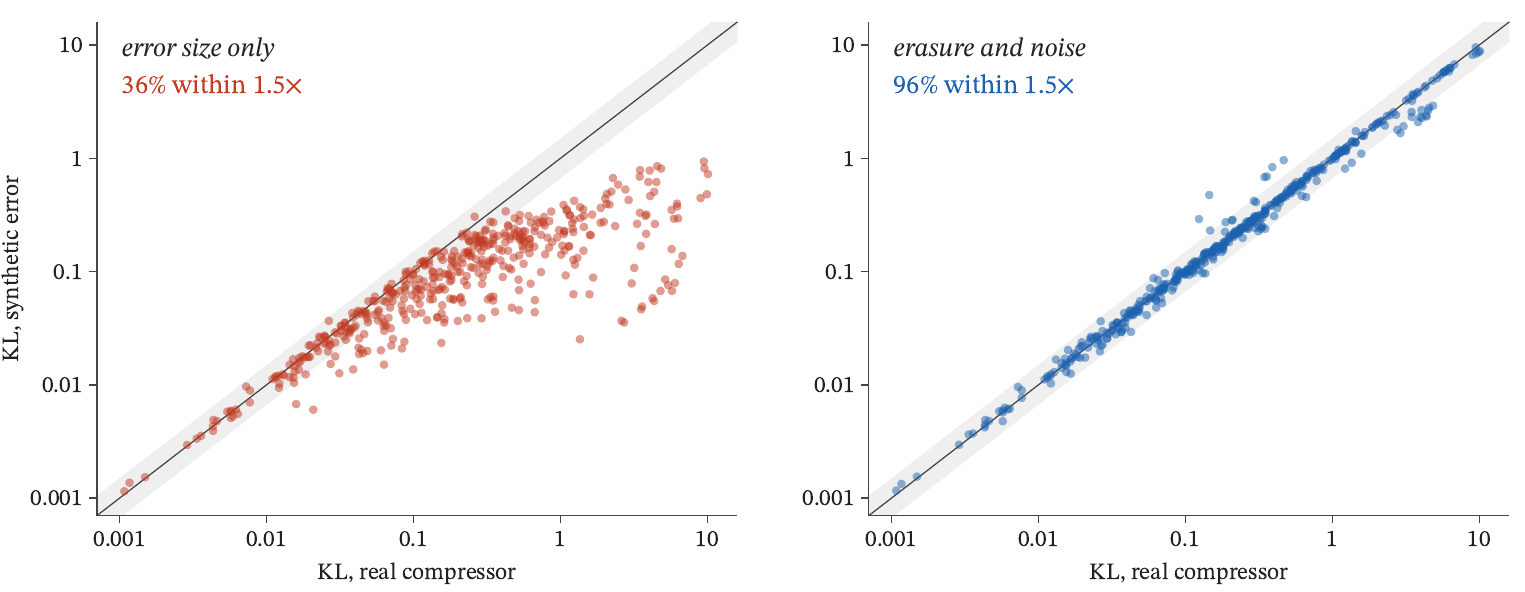}
  \caption{\textbf{Erasure and noise reproduce the damage of real compressors; error size does not.}
  Each point is one compressor on one model, layer and text (460 in total).
  The horizontal axis is the output KL of the real compressor, the vertical axis that of a synthetic error built without it.
  \textbf{Left:} the synthetic error copies the size of the real error on every token and in every subspace.
  \textbf{Right:} it also copies how much of that error is erased signal.
  The gray band marks agreement within 1.5$\times$.}
  \label{fig:test}
\end{figure*}

If the split captures what matters, the compressor itself should be replaceable.
For each compressor we record the erasure $a_k$ of every subspace and the noise energy it leaves on every token.
Both come from the states alone; the damage the compressor does is never used.
We then discard the compressor and build
\begin{equation}
\label{eq:synthetic}
\tilde{x}_k = (1-a_k)\,x_k + \|n_k\|\,\xi_k ,
\end{equation}
where $\xi_k$ is a random Gaussian direction, and compare the output KL of $\tilde{x}$ with that of the real $\hat{x}$.
The control copies the same energies but treats all of the error as noise.
It knows the size of the error on every token in every subspace, which is more than any squared-error criterion uses.

\paragraph{Setup.}
The 23 compressors cover PCA, random projection, top-$k$ sparsification, Lloyd--Max and uniform-grid quantizers, product quantization, mixtures of these, and swapping a state for its nearest neighbor among other tokens.
We test five models: Qwen3-4B and 8B \citep{qwen2025qwen3}, Llama-3.1-8B \citep{grattafiori2024llama3}, Mistral-7B \citep{jiang2023mistral} and Gemma-2-9B \citep{gemma2024gemma2}.
Each compressor acts on one layer, at a quarter, half or three quarters of the depth.
All of them are fitted on WikiText \citep{merity2017pointer} and tested on held-out WikiText and, at half depth, on code from HumanEval \citep{chen2021humaneval}.
\Cref{app:protocol} details all 23 compressors together with an ablation comparing per-token versus norm-proportional noise placement (\cref{tab:placement}).

\paragraph{Result.}
Copying the error size underestimates the damage, by up to 85$\times$, and lands within 1.5$\times$ of the truth in 36\% of the settings.
Copying erasure and noise reaches 96\%, with a median error of 1.04$\times$, while the damage itself spans four orders of magnitude (\cref{fig:test}).
The result carries over between models, depths and texts (\cref{tab:breadth}), although no compressor was fitted on code.

\Cref{tab:main} goes through the compressors one by one.
For those that erase nothing, the size of the error is all one needs.
The more a compressor erases, the further error size falls behind, down to a seventh of the real damage for PCA at 60\% of the variance.
Once erasure is copied too, the ratio returns to about one for all but the nearest-token swap.

\begin{table}[t]
\centering
\caption{\textbf{The more a compressor erases, the more error size misses.}
All 23 compressors, sorted by the erased share of their error.
Ratio is the damage of the synthetic error divided by that of the real compressor, so 1 is perfect; hits counts the settings within 1.5$\times$, out of 20.
Shares and ratios are medians over the 20 settings; a factor in parentheses is a scale applied to the output.}
\label{tab:main}
\vspace{2pt}
\footnotesize
\setlength{\tabcolsep}{1.8pt}
\begin{tabular}{@{}lccccc@{}}
\toprule
 & & \multicolumn{2}{c}{size only} & \multicolumn{2}{c}{erasure + noise} \\
\cmidrule(lr){3-4}\cmidrule(l){5-6}
Compressor & erased & ratio & hits & ratio & hits \\
\midrule
PCA, $R^2=0.6$ & 100\% & 0.14 & 0 & 1.00 & 20 \\
PCA, $R^2=0.75$ & 96\% & 0.19 & 0 & 1.00 & 20 \\
PCA, $R^2=0.9$ & 94\% & 0.30 & 0 & 1.00 & 20 \\
PCA, $R^2=0.95$ & 91\% & 0.41 & 0 & 0.99 & 20 \\
PCA blocks, 4 to 0 bits & 83\% & 0.32 & 0 & 1.00 & 20 \\
PCA blocks, 2 to 0 bits & 80\% & 0.24 & 0 & 1.00 & 20 \\
random proj., $H/8$ & 67\% & 0.19 & 0 & 0.98 & 20 \\
top-$k$, 10\% & 49\% & 0.36 & 0 & 0.99 & 17 \\
product quant., 16-d & 49\% & 0.32 & 0 & 1.01 & 17 \\
nearest-token swap & 41\% & 0.13 & 0 & 0.65 & 9 \\
PCA, 1-bit tail & 36\% & 0.55 & 0 & 0.99 & 20 \\
Lloyd--Max 1-bit & 36\% & 0.60 & 3 & 0.99 & 20 \\
random proj., $H/2$ & 36\% & 0.44 & 0 & 0.91 & 18 \\
product quant., 8-d & 30\% & 0.54 & 1 & 0.98 & 19 \\
top-$k$, 30\% & 19\% & 0.66 & 10 & 0.97 & 20 \\
Lloyd--Max 2-bit & 12\% & 0.83 & 19 & 1.01 & 20 \\
Lloyd--Max 1-bit ($1.3\times$) & 7\% & 0.77 & 17 & 0.98 & 20 \\
top-$k$, 50\% & 6\% & 0.86 & 17 & 1.00 & 20 \\
Lloyd--Max 3-bit & 3\% & 0.96 & 20 & 1.00 & 20 \\
uniform grid 2-bit & 0\% & 1.02 & 20 & 1.01 & 20 \\
uniform grid 3-bit & 0\% & 1.03 & 20 & 1.02 & 20 \\
uniform grid 4-bit & 0\% & 1.02 & 20 & 1.02 & 20 \\
Lloyd--Max 2-bit ($1.13\times$) & 0\% & 1.03 & 20 & 1.03 & 20 \\
\midrule
all settings & & & 167/460 & & 440/460 \\
\bottomrule
\end{tabular}

\end{table}

\begin{table*}[t]
\centering
\caption{\textbf{The erasure--noise model holds across models, depths, and texts.}
Number of compressors, out of 23, whose damage is reproduced within 1.5$\times$; the median error factor is in parentheses.}
\label{tab:breadth}
\vspace{2pt}
\small
\begin{tabular}{@{}lcccccc@{}}
\toprule
Layer, text & Qwen3-4B & Qwen3-8B & Llama-3.1-8B & Mistral-7B & Gemma-2-9B & All \\
\midrule
\multicolumn{7}{@{}l}{\emph{Synthetic error copies erasure and noise}} \\
\quad shallow, prose & 22 {\scriptsize(1.03)} & 22 {\scriptsize(1.01)} & 23 {\scriptsize(1.04)} & 22 {\scriptsize(1.05)} & 23 {\scriptsize(1.13)} & 112/115 \\
\quad middle, prose & 22 {\scriptsize(1.07)} & 22 {\scriptsize(1.03)} & 22 {\scriptsize(1.02)} & 22 {\scriptsize(1.06)} & 23 {\scriptsize(1.06)} & 111/115 \\
\quad deep, prose & 22 {\scriptsize(1.02)} & 22 {\scriptsize(1.02)} & 22 {\scriptsize(1.03)} & 22 {\scriptsize(1.04)} & 23 {\scriptsize(1.03)} & 111/115 \\
\quad middle, code & 23 {\scriptsize(1.04)} & 23 {\scriptsize(1.05)} & 20 {\scriptsize(1.05)} & 21 {\scriptsize(1.08)} & 19 {\scriptsize(1.04)} & 106/115 \\
\addlinespace[2pt]
\multicolumn{7}{@{}l}{\emph{Synthetic error copies error size only}} \\
\quad shallow, prose & 10 {\scriptsize(1.55)} & 9 {\scriptsize(1.66)} & 8 {\scriptsize(2.29)} & 8 {\scriptsize(2.39)} & 6 {\scriptsize(2.25)} & 41/115 \\
\quad middle, prose & 9 {\scriptsize(1.68)} & 8 {\scriptsize(1.83)} & 7 {\scriptsize(2.84)} & 8 {\scriptsize(2.44)} & 9 {\scriptsize(1.64)} & 41/115 \\
\quad deep, prose & 9 {\scriptsize(1.67)} & 9 {\scriptsize(1.76)} & 9 {\scriptsize(1.96)} & 8 {\scriptsize(1.85)} & 9 {\scriptsize(2.31)} & 44/115 \\
\quad middle, code & 9 {\scriptsize(1.88)} & 9 {\scriptsize(1.61)} & 7 {\scriptsize(4.56)} & 9 {\scriptsize(2.16)} & 7 {\scriptsize(2.77)} & 41/115 \\
\bottomrule
\end{tabular}

\end{table*}

\begin{figure}[t]
  \centering
  \safefig{\columnwidth}{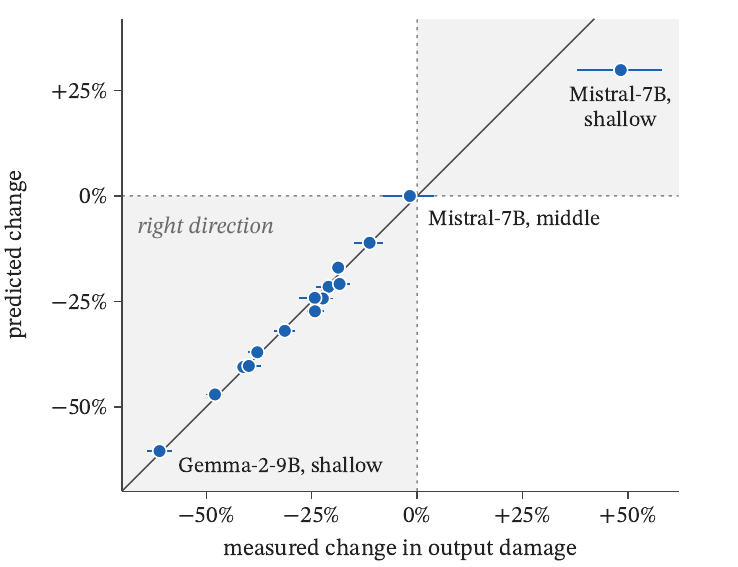}
  \caption{\textbf{The erasure--noise model predicts when scaling up helps.}
  Change of the output KL when a 1-bit state is scaled up by 1.3$\times$, for five models at three depths on 48 new passages.
  Lines are 95\% intervals of the measurement; shading marks predictions with the right direction.
  The prediction uses the synthetic error of \cref{eq:synthetic}.}
  \label{fig:scaling}
\end{figure}

\paragraph{Predicting scaling reversals.}
Scaling up is not universally beneficial: in a shallow layer of Mistral-7B it increases KL by 48\%, and in the middle layer it leaves KL nearly unchanged.
The erasure--noise model predicts both outcomes (\cref{fig:scaling,tab:scaling}).
Across all 15 model--depth pairs it predicts the sign correctly every time, and outside shallow Mistral-7B it matches the measured percentage change within roughly 3 percentage points.
The sign is governed by a layer's relative sensitivity to erasure versus noise, which the synthetic perturbation directly evaluates.

\begin{figure}[t]
  \centering
  \safefig{\columnwidth}{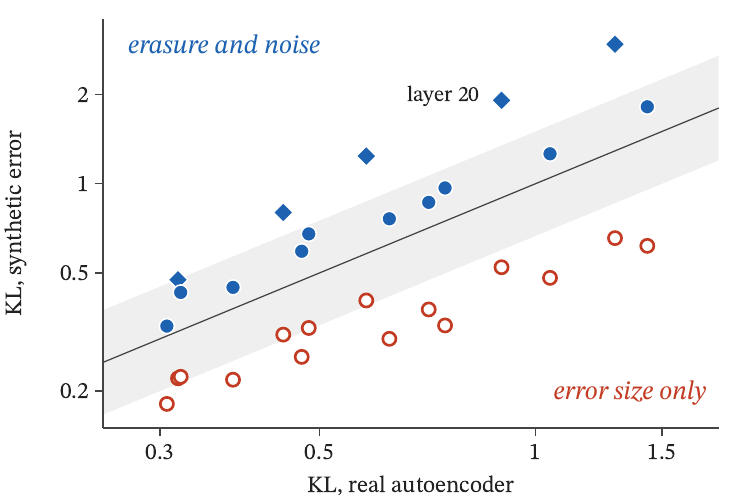}
  \caption{\textbf{Sparse autoencoders mark the boundary of the model.}
  Fifteen public autoencoders for Gemma-2-9B-it, five sparsity levels at each of layers 9, 20 and 31.
  The erasure--noise model overestimates their damage, most of all in layer 20 (diamonds); error size alone underestimates it.
  The gray band marks agreement within 1.5$\times$.}
  \label{fig:sae}
\end{figure}

\paragraph{Boundaries of the two-parameter model.}
Three regimes fall outside it.
First, the nearest-token swap tends to do more damage than predicted because it injects the features of a different token into the state, which is neither erasure nor random noise.
Second, on code, top-$k$ sparsification and product quantization at their coarsest settings tend to do less damage than predicted.
Third, sparse autoencoders expose the limits of treating erasure as uniform across features.
Their errors are known to hurt more than random ones of equal size, and uniform shrinkage does not explain the gap \citep{gurnee2024sae}.
For 15 public autoencoders on Gemma-2-9B \citep{lieberum2024gemmascope}, 34\% to 60\% of the error is erased signal.
Yet the erasure--noise model overestimates their damage by 1.3$\times$ in the median and up to 2.3$\times$ in the middle layer (\cref{fig:sae}): sparse autoencoders appear to omit lower-importance features selectively, a feature-specific distinction that our two aggregate quantities cannot express.

\section{Why Erasure Hurts: The Neurons That Are Open}
\label{sec:gates}

\begin{figure}[t]
  \centering
  \safefig{\columnwidth}{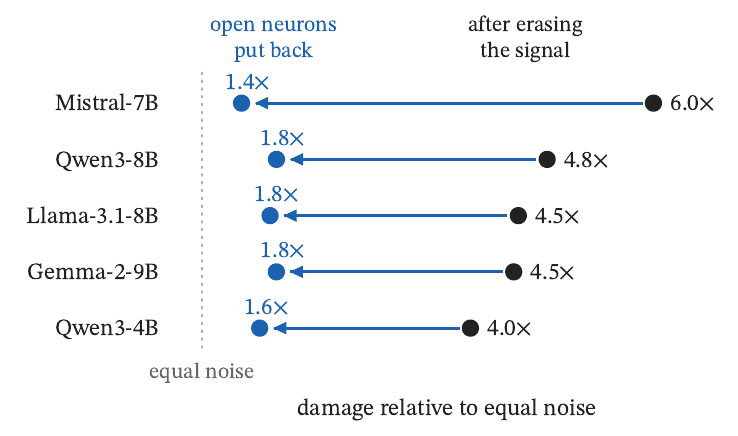}
  \caption{\textbf{The extra damage flows mainly through open neurons.}
  PCA keeps 60\% of the variance in the middle layer and erases the rest.
  Black: damage relative to matched noise.
  Blue: the same ratio after the downstream MLP neurons that are open for each token, about a fifth of all, are restored to their clean values in both runs.
  \Cref{tab:gates} has the controls and 95\% intervals.}
  \label{fig:gates}
\end{figure}

Why are language models far more sensitive to signal erasure than to uncorrelated noise?
Modern MLP layers are gated: a neuron outputs $\phi(g)\,v$ and contributes mainly when its gate $g$ is positive \citep{shazeer2020glu}.
For any one token, only about a fifth of the neurons are open.
They are open \emph{because of} what the token carries.
Erasing the token's signal should therefore strike exactly these neurons, while random noise has no reason to single them out.

\paragraph{Experiment.}
We erase the low-variance directions of the middle layer and, as a reference, add noise matched to the erasure in norm and in angle on every token.
Erasure does 4.0 to 6.0 times more damage.
We then re-run the forward pass while restoring a chosen subset of downstream neurons to their clean activations in every subsequent MLP layer.
If the extra damage flows through that set, it should disappear.

\paragraph{Result.}
Restoring the open neurons removes 76\% to 91\% of the excess damage: the ratio falls to 1.4--1.8$\times$, leaving only 9\% to 24\% (\cref{fig:gates}).
Two controls show that this is specific (\cref{tab:gates}).
Restoring as many neurons, chosen because they are open for \emph{another} token, leaves about half.
Restoring all closed neurons, a set four times larger, tends to leave more still.
What drives the excess damage is therefore token-specific neuron activation.
In Gemma-2-9B the closed neurons carry a visible part as well.

\paragraph{Depth scaling, local curvature, and generality.}
The gap over matched noise widens steeply with erasure depth: removing a third of the amplitude in these directions costs 2.2 to 4.8 times more than equal-energy noise, whereas full erasure costs 6.6 to 14.8 times more, explaining why dropping a dimension is far worse than coarse quantization.
Under mild erasure (90\% variance retained), absolute damage is small and open-neuron routing becomes model-dependent, dominating in Llama, Mistral, and Gemma but not in the two Qwen3 models (\cref{tab:gates}).
Complementarily, a second-order Fisher curvature decomposition confirms that marginal error statistics explain virtually none of the gap; instead, alignment with the local curvature at each token and cross-token interaction account for almost all of it (\cref{tab:curvature}).
Finally, the erasure penalty is not specific to these five checkpoints: across 19 dense LLMs from 0.4B to 15B parameters, erasure incurs 2.2 to 7.7 times more damage than norm- and angle-matched noise (\cref{tab:19models}).

\section{Two Rules for Caches Below Two Bits}
\label{sec:rules}

\begin{figure}[t]
  \centering
  \safefig{\columnwidth}{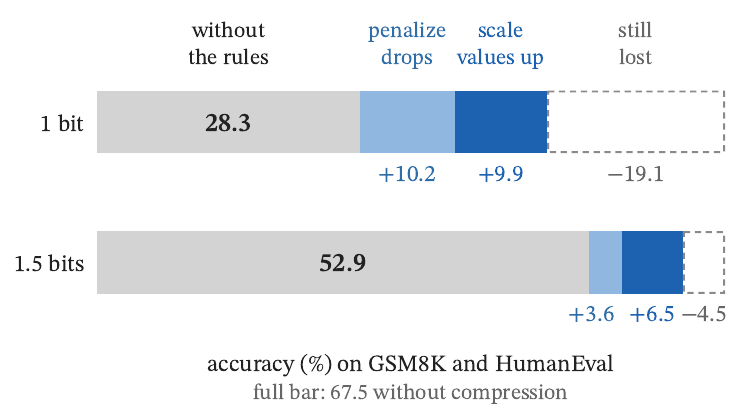}
  \caption{\textbf{Each rule wins back lost accuracy.}
  Accuracy on GSM8K and HumanEval with the keys and values of every layer compressed, pooled over three LLMs (1{,}260 questions per setting).
  Each blue segment is the gain from adding one more rule, starting with the first.
  In the other order, the gains at 1.5 bits are 3.0 points from scaling and 7.1 from the penalty.
  The 95\% interval of each accuracy is about $\pm2.5$ points.}
  \label{fig:rules}
\end{figure}

\begin{table*}[t]
\centering
\caption{\textbf{Accuracy by model and task (\%).}
All layers' keys and values are compressed while the model generates.
GSM8K: 256 questions; HumanEval: all 164 problems.}
\label{tab:tasks}
\vspace{2pt}
\small
\begin{tabular}{@{}lccccccc@{}}
\toprule
 & \multicolumn{2}{c}{Qwen3-4B} & \multicolumn{2}{c}{Llama-3.1-8B} & \multicolumn{2}{c}{Mistral-7B} & \\
\cmidrule(lr){2-3}\cmidrule(lr){4-5}\cmidrule(lr){6-7}
 & GSM8K & HEval & GSM8K & HEval & GSM8K & HEval & All \\
\midrule
uncompressed & 85.9 & 70.7 & 83.6 & 57.3 & 57.4 & 36.6 & 67.5 \\
\midrule
\multicolumn{8}{@{}l}{\emph{1.5 bits per dimension}} \\
\quad neither rule & \textbf{83.2} & 61.6 & 74.6 & 4.3 & 49.6 & 17.1 & 52.9 \\
\quad penalize drops & 79.7 & 62.2 & 77.3 & 23.2 & 50.0 & 25.6 & 56.5 \\
\quad scale values up & 78.1 & 64.0 & 77.7 & 22.6 & 48.0 & 25.0 & 56.0 \\
\quad both rules & 78.9 & \textbf{70.1} & \textbf{82.0} & \textbf{51.2} & \textbf{53.9} & \textbf{27.4} & \textbf{63.0} \\
\midrule
\multicolumn{8}{@{}l}{\emph{1 bit per dimension}} \\
\quad neither rule & 73.0 & 7.9 & 29.7 & 0.0 & 31.6 & 0.0 & 28.3 \\
\quad penalize drops & \textbf{78.9} & 27.4 & 56.6 & 1.2 & 35.2 & 0.6 & 38.5 \\
\quad scale values up & 78.5 & 26.2 & 56.6 & 0.0 & 35.9 & 0.0 & 38.2 \\
\quad both rules & 77.7 & \textbf{57.3} & \textbf{68.8} & \textbf{15.2} & \textbf{42.6} & \textbf{4.3} & \textbf{48.4} \\
\bottomrule
\end{tabular}

\end{table*}

Above 2 bits, quantizers erase little and the usual practice works.
Below 2 bits, erasure enters in two places.
A bit allocator starts to give some blocks no bits at all, and the blocks that keep one or two bits come back shrunken.
Each place calls for one rule.

\paragraph{Rule 1: penalize dropped blocks.}
We compress the keys and values of all layers in blocks of 128 principal components, with 0 to 4 bits per block chosen by an exact dynamic program.
The standard cost of a block with $b$ bits is its relative error $D_b$, weighted by the sensitivity of the layer.
Since a dropped block is pure erasure, we multiply its cost by $\kappa$, the price of erased energy relative to the error of a 1-bit quantizer, measured once per layer on eight passages and clipped to $[1.2, 4]$.
The allocator then drops fewer blocks: 16\% to 27\% instead of about a third at 1.5 bits.

\paragraph{Rule 2: scale values back up.}
A value stored with $b$ bits is decoded with the scale $1/(1-D_b)$, undoing its erasure at zero extra memory since the scale depends only on $b$ (cf.\ \citealp{lex2026bias}).
We leave keys unscaled: they act through attention softmax, where rescaling helps some models and hurts others.

\paragraph{Result.}
We let three models solve GSM8K \citep{cobbe2021gsm8k} and HumanEval with every layer compressed (\cref{fig:rules,tab:tasks}).
At 1 bit, accuracy rises from 28.3\% with neither rule to 48.4\% with both, against 67.5\% without compression.
At 1.5 bits it rises from 52.9\% to 63.0\%.
Neither rule gets there alone: using both beats either one by 6.5 to 10.2 points, and all four paired 95\% intervals exclude zero.
They address different blocks, the ones that were dropped and the ones that were kept, so their gains add up.

At 1 bit both tasks gain, by 18 points on GSM8K and 23 on HumanEval, though code remains out of reach for Llama and Mistral.
At 1.5 bits the gain comes mostly from code, and above all from Llama-3.1-8B, which solves 4\% of HumanEval with neither rule and 51\% with both.
On GSM8K, where less is lost at this rate, the two rules add 2.5 points, which is within the uncertainty (\cref{app:kv}; comparisons with external allocators appear in \cref{tab:rescue}).

\paragraph{Multi-layer additivity and why the simple rules suffice.}
Our replacement test evaluated one layer at a time; to test whether erasure and noise compose across an entire cache, we sum single-layer erasure and noise costs (measured on eight calibration passages) across all blocks and layers and compare against the measured KL of 81 all-layer allocations on held-out text (\cref{tab:alllayers}).
At fixed bit rates, the additive forecast ranks allocations with an average rank correlation of 0.82 (versus 0.16 for error-magnitude weighting) and lands within $1.5\times$ of measured KL in 71/81 cases (versus 63/81), falling short mainly at unscaled 1 bit where compounding error reaches up to $2.9\times$ the additive sum.
Using this full additive model to optimize per-block bit counts and gains lowers KL by another 6\% to 16\% but yields no further accuracy improvement (\cref{tab:finer}), confirming that the two simple rules already capture the practical gain.

\section{Related Work and Limitations}
\label{sec:related}

\paragraph{Anisotropic and bias-corrected compression errors.}
That error along a vector costs more than error across it is known from vector search \citep{guo2020scann}, and the scale that balances the two has been derived there in concurrent work \citep{tepper2026gain}.
Bias correction is standard for quantized weights \citep{banner2019post,nagel2019dfq}, and \citet{lex2026bias} concurrently applies it to cached keys and values.
We show that this one distinction accounts for the damage of very different compressors inside a language model, and trace where the damage comes from.

\paragraph{Compressing states and caches.}
Low-bit caches \citep{liu2024kivi,li2025kvtuner}, rotated quantizers \citep{ashkboos2024quarot,tseng2024quipsharp,liu2024spinquant} and low-rank methods \citep{ashkboos2024slicegpt,chang2024palu,wang2024svdllm} are usually studied apart.
Joint schemes choose bits and rank together \citep{kang2024gear,ha2026kvcobra}, and several works note that variance is a poor guide to importance \citep{salfati2026variance,shihab2026beyond}.
The split explains why bits and rank do not trade at par: they buy different kinds of error.

\paragraph{Sensitive directions.}
Language models react more to some perturbations than to others of equal size.
This has been studied for autoencoder errors \citep{gurnee2024sae,engels2025dark} and for feature directions \citep{dasilva2026evidence}.
\citet{lee2024sensitive} observe in GPT-2 that perturbations which contain the negative of the state itself change the output more, the closest precedent for what we call erasure.
Our controls are built from the error of a real compressor, token by token, which lets us ask what a compressor must preserve.

\paragraph{Limitations.}
Our replacement test reads subspace erasure and noise energy directly from compressed states one layer at a time, so it characterizes single-layer damage rather than predicting it from uncompressed states alone; across full caches the additive extension reliably ranks allocations, but at unscaled 1 bit it can underestimate total KL magnitude.
Our main experiments evaluate models up to 9B parameters on prose, arithmetic, and code using simulated quantization without reporting wall-clock runtime.
Finally, why pretraining induces such selective sensitivity to a token's own signal remains an open question.

\section{Conclusion}
Compressing a hidden state produces two distinct error components: uncorrelated noise and signal erasure.
Squared error weights them equally, whereas language models penalize erasure far more severely.
Distinguishing the two accounts for the output damage of 23 diverse compressors, explains why increasing MSE can improve model fidelity, traces the excess damage to token-active MLP neurons, and yields two zero-overhead rules that substantially recover sub-2-bit KV-cache accuracy.
When a representation compressor must accept distortion, it should sacrifice precision before it erases signal.

\section*{Impact Statement}
This work studies how compression distorts the internal states of pretrained language models. The findings inform compression schemes that need less memory and bandwidth, which can lower the hardware and energy cost of deployment. All experiments use publicly available checkpoints and standard benchmarks without introducing new generative capabilities; all scripts and calibration utilities will be released upon publication.

\section*{AI Disclosure Statement}
Large-language-model coding assistants were used to assist with experiment automation scripts, figure generation, literature cross-checking, and manuscript editing. All mathematical proofs, raw measurements, tables, figures, and scientific claims were independently verified against raw execution logs by the authors, who take full responsibility for the paper.

\bibliography{references}
\bibliographystyle{icml2027}

\clearpage
\appendix
\onecolumn
\section{Derivations}
\label{app:derivations}

\paragraph{Erasure of a centroid quantizer.}
Let $x$ be a zero-mean scalar and $Q(x)=\E[x\mid \text{cell of }x]$, the reconstruction rule of the Lloyd--Max quantizer \citep{max1960quantizing,lloyd1982least}.
Conditioning on the cell gives $\E[Q(x)\,x]=\E[Q(x)^2]$, so the error $e=Q(x)-x$ satisfies $\E[Q(x)\,e]=0$ and
\[
D \;\triangleq\; \frac{\E[e^2]}{\E[x^2]} \;=\; 1-\frac{\E[Q(x)^2]}{\E[x^2]} .
\]
The coefficient of $Q(x)$ on $x$ is therefore $\E[Q(x)\,x]/\E[x^2]=1-D$, that is, $a=D$.
The remainder $n=Q(x)-(1-D)x$ has energy $\E[n^2]=(1-D)\E[x^2]-(1-D)^2\E[x^2]=D(1-D)\E[x^2]$.
The erased part of the error is $a^2\E[x^2]=D^2\E[x^2]$, which is the share $D$ of the total $D\,\E[x^2]$.
For a Gaussian input, $D=1-2/\pi=0.363$ at 1 bit, $0.117$ at 2 bits and $0.035$ at 3 bits.
A random rotation before quantization makes the coordinates of a hidden state close to Gaussian; the shares we measure on real states are 36\%, 12\% and 3\%.

\paragraph{Projection.}
For a dropped principal direction, $\hat{x}_k=0$, so $a_k=1$ and $n_k=0$.
Kept directions have $a_k=0$ and $n_k=0$.

\paragraph{Scaling.}
Multiplying $Q(x)$ by $g$ gives $a=1-g(1-D)$ and noise energy $g^2D(1-D)\,\E[x^2]$.
If erased energy costs $\kappa$ per unit and noise costs 1, the total cost $\kappa\,(1-g(1-D))^2+g^2D(1-D)$ is smallest at
\[
g^\star=\frac{\kappa}{\kappa(1-D)+D}.
\]
Up to notation this is the scale that \citet{tepper2026gain} derive from an anisotropic loss.
The erasure is zero at $g=1/(1-D)$, the limit for large $\kappa$.

\section{Protocol}
\label{app:protocol}

\paragraph{States.}
We take the output $h$ of one decoder layer and leave the first four tokens untouched, since they carry attention sinks \citep{xiao2024streamingllm,sun2024massive}.
Each state is divided by its RMS, and the mean $\mu$ of the calibration states is subtracted.
Compressors act on the result $x$; the output is mapped back with the same mean and the same RMS, and the remaining layers run unchanged.
Damage is the KL divergence from the clean next-token distribution to the compressed one, averaged over tokens.

\paragraph{Data.}
PCA bases, codebooks and means are fitted on 80 passages of WikiText-2 train, up to 384 tokens each.
Damage is measured on 24 passages of the test split, up to 256 tokens each, or on 24 HumanEval problems (prompt and reference solution).
The scaling experiment in \cref{fig:scale,fig:scaling} uses 48 disjoint held-out test passages.
All evaluations ran deterministically on a single GPU.

\paragraph{Compressors.}
The 23 compressors are:
PCA that keeps 60, 75, 90 or 95\% of the variance;
Lloyd--Max quantization after a random rotation at 1, 2 and 3 bits, and the scaled versions at 1 bit ($1.3\times$) and 2 bits ($1.13\times$);
uniform grids between the minimum and maximum of groups of 64 coordinates at 2, 3 and 4 bits;
random projection to $H/8$ and $H/2$ dimensions with the best linear decoder;
keeping the largest 10, 30 or 50\% of the coordinates;
product quantization with 256 centroids per 8 or 16 coordinates;
PCA at 60\% with a 1-bit remainder;
PCA blocks with bits falling from 4 or 2 down to 0;
and replacing a state by its nearest neighbor among the calibration states.

\paragraph{Synthetic errors.}
The subspaces are ten contiguous blocks of principal components with edges at 0, 4, 16, 64, 256, 512, 900, 1400 and 2000, plus the rank that holds 60\% of the variance.
The erasure $a_k$ is one number per block, pooled over tokens.
The noise energy $\|n_k\|^2$ is recorded for every token and block, and the noise direction is drawn at random.
The control uses $a_k=0$ and the full error energy of every token and block.

\paragraph{Evaluation metrics.}
For synthetic replacement tests, we report the fraction of settings whose predicted KL lies within a $1.5\times$ factor of the real compressor, together with the median multiplicative error factor $\max(\hat{y}/y,\, y/\hat{y})$.
For scaling interventions (\cref{fig:scaling,tab:scaling}) and open-neuron ablations (\cref{tab:gates}), we report 95\% bootstrap confidence intervals across evaluation passages.
For downstream benchmarks (\cref{tab:tasks}), intervals come from a paired bootstrap across questions within each model and task.

\paragraph{Ablation on noise placement.}
Our main synthetic perturbation matches each token's measured noise energy $\|n_k\|^2$ within every subspace.
As a simpler ablation requiring no per-token measurement, we also evaluate distributing a block's pooled noise energy across tokens in proportion to their norm (\cref{tab:placement}).
Even this pooled variant reproduces 101 of 115 middle-layer settings within $1.5\times$ (versus 44 for its error-size control), while per-token energy matching captures the highly uneven per-token noise of Mistral-7B and raises middle-layer agreement to 111 of 115.

\section{Additional Results on the Erasure--Noise Model}
\label{app:law}

\Cref{tab:compressors} lists every compressor in the middle layer, and \cref{tab:scaling} gives the full 15-setting scaling results plotted in \cref{fig:scaling}.
Across all 460 settings, 20 fall outside the $1.5\times$ band: 11 are the nearest-token swap (consistently underestimated), and the remaining 9 occur on code---coarsest top-$k$ (10\%) and product quantization, which the model overestimates by up to $3.3\times$, plus two random projections that it underestimates.

\begin{table}[h]
\centering
\caption{\textbf{All compressors, middle layer, prose.}
Error is relative squared error and erased is the erased share of it, both for Qwen3-4B.
KL is the damage of the real compressor; E+N and size are the KL of the two synthetic errors divided by it, so 1.00 is perfect.}
\label{tab:compressors}
\vspace{2pt}
\resizebox{\textwidth}{!}{
\begin{tabular}{@{}lcc*{5}{ccc}@{}}
\toprule
 & & & \multicolumn{3}{c}{Qwen3-4B} & \multicolumn{3}{c}{Qwen3-8B} & \multicolumn{3}{c}{Llama-3.1-8B} & \multicolumn{3}{c}{Mistral-7B} & \multicolumn{3}{c}{Gemma-2-9B} \\
\cmidrule(lr){4-6}\cmidrule(lr){7-9}\cmidrule(lr){10-12}\cmidrule(lr){13-15}\cmidrule(lr){16-18}
Compressor & error & erased & KL & E+N & size & KL & E+N & size & KL & E+N & size & KL & E+N & size & KL & E+N & size \\
\midrule
PCA, $R^2=0.6$ & 0.489 & 100\% & 1.222 & 1.00 & 0.18 & 1.143 & 1.01 & 0.15 & 1.302 & 1.01 & 0.10 & 1.084 & 1.01 & 0.09 & 1.065 & 1.01 & 0.14 \\
PCA, $R^2=0.75$ & 0.341 & 91\% & 0.616 & 0.94 & 0.23 & 0.561 & 1.00 & 0.21 & 0.736 & 1.00 & 0.13 & 0.522 & 0.99 & 0.09 & 0.405 & 1.00 & 0.22 \\
PCA, $R^2=0.9$ & 0.173 & 94\% & 0.156 & 1.00 & 0.47 & 0.152 & 0.99 & 0.46 & 0.320 & 0.98 & 0.18 & 0.154 & 0.97 & 0.15 & 0.145 & 0.98 & 0.27 \\
PCA, $R^2=0.95$ & 0.102 & 87\% & 0.086 & 1.00 & 0.49 & 0.084 & 0.97 & 0.53 & 0.162 & 0.92 & 0.23 & 0.063 & 0.89 & 0.24 & 0.071 & 1.00 & 0.31 \\
Lloyd--Max 1-bit & 0.363 & 36\% & 0.281 & 0.99 & 0.67 & 0.213 & 1.00 & 0.60 & 0.277 & 0.99 & 0.35 & 0.284 & 0.93 & 0.73 & 0.308 & 0.99 & 0.61 \\
Lloyd--Max 2-bit & 0.117 & 12\% & 0.071 & 1.02 & 0.93 & 0.048 & 0.97 & 0.87 & 0.035 & 1.01 & 0.72 & 0.072 & 0.98 & 0.89 & 0.069 & 0.76 & 0.69 \\
Lloyd--Max 3-bit & 0.034 & 3\% & 0.036 & 0.80 & 0.81 & 0.014 & 1.08 & 1.05 & 0.008 & 1.00 & 0.91 & 0.027 & 0.83 & 0.83 & 0.015 & 0.84 & 0.85 \\
Lloyd--Max 1-bit, scaled 1.30$\times$ & 0.420 & 7\% & 0.235 & 1.01 & 0.82 & 0.183 & 0.96 & 0.75 & 0.151 & 0.98 & 0.66 & 0.267 & 0.89 & 0.73 & 0.189 & 0.96 & 0.80 \\
Lloyd--Max 2-bit, scaled 1.13$\times$ & 0.133 & 0\% & 0.067 & 1.03 & 1.03 & 0.047 & 0.95 & 0.95 & 0.025 & 1.06 & 1.06 & 0.066 & 1.02 & 1.02 & 0.042 & 1.07 & 1.08 \\
uniform grid 2-bit & 0.231 & 0\% & 0.128 & 0.89 & 0.91 & 0.128 & 0.97 & 0.98 & 0.071 & 1.09 & 1.10 & 0.117 & 1.01 & 1.02 & 0.111 & 1.06 & 1.07 \\
uniform grid 3-bit & 0.042 & 0\% & 0.026 & 1.37 & 1.38 & 0.023 & 1.17 & 1.17 & 0.012 & 1.00 & 1.00 & 0.041 & 1.02 & 1.02 & 0.019 & 1.12 & 1.15 \\
uniform grid 4-bit & 0.009 & 0\% & 0.027 & 0.83 & 0.83 & 0.007 & 1.32 & 1.33 & 0.003 & 1.03 & 1.02 & 0.030 & 0.94 & 0.94 & 0.005 & 1.08 & 1.07 \\
random projection, $H/8$ & 0.560 & 65\% & 1.235 & 0.94 & 0.23 & 0.949 & 1.00 & 0.21 & 1.608 & 0.98 & 0.13 & 1.432 & 0.96 & 0.11 & 1.200 & 0.97 & 0.22 \\
random projection, $H/2$ & 0.207 & 36\% & 0.174 & 0.91 & 0.54 & 0.135 & 0.95 & 0.57 & 0.296 & 0.82 & 0.30 & 0.155 & 0.82 & 0.28 & 0.176 & 0.84 & 0.46 \\
top-$k$, 10\% & 0.343 & 45\% & 0.401 & 0.77 & 0.38 & 0.314 & 0.72 & 0.33 & 0.462 & 0.97 & 0.23 & 0.209 & 1.37 & 0.28 & 0.292 & 1.44 & 0.64 \\
top-$k$, 30\% & 0.116 & 18\% & 0.083 & 0.87 & 0.60 & 0.063 & 0.76 & 0.56 & 0.062 & 0.94 & 0.53 & 0.048 & 0.91 & 0.41 & 0.072 & 0.98 & 0.76 \\
top-$k$, 50\% & 0.037 & 6\% & 0.020 & 1.21 & 0.90 & 0.015 & 0.99 & 0.76 & 0.012 & 1.02 & 0.84 & 0.016 & 1.28 & 0.43 & 0.019 & 0.90 & 0.91 \\
product quantization, 8-d & 0.290 & 29\% & 0.230 & 0.97 & 0.63 & 0.131 & 0.74 & 0.49 & 0.130 & 1.01 & 0.44 & 0.065 & 1.29 & 0.51 & 0.139 & 1.02 & 0.63 \\
product quantization, 16-d & 0.497 & 48\% & 0.781 & 0.81 & 0.33 & 0.317 & 0.77 & 0.35 & 0.447 & 1.01 & 0.24 & 0.207 & 1.36 & 0.28 & 0.302 & 1.36 & 0.55 \\
PCA head and 1-bit tail & 0.178 & 36\% & 0.150 & 0.99 & 0.59 & 0.112 & 0.99 & 0.55 & 0.103 & 1.02 & 0.41 & 0.070 & 0.96 & 0.45 & 0.110 & 0.94 & 0.47 \\
PCA blocks at 4 to 0 bits & 0.187 & 59\% & 0.163 & 1.02 & 0.58 & 0.230 & 1.00 & 0.40 & 0.518 & 1.01 & 0.16 & 0.348 & 0.99 & 0.16 & 0.230 & 0.97 & 0.33 \\
PCA blocks at 2 to 0 bits & 0.368 & 61\% & 0.455 & 0.98 & 0.42 & 0.558 & 1.03 & 0.28 & 1.010 & 0.99 & 0.14 & 0.834 & 0.96 & 0.19 & 0.613 & 0.99 & 0.32 \\
nearest-token swap & 1.008 & 39\% & 3.959 & 0.59 & 0.16 & 4.343 & 0.55 & 0.12 & 4.071 & 0.56 & 0.11 & 4.382 & 0.53 & 0.06 & 3.480 & 0.92 & 0.23 \\
\bottomrule
\end{tabular}
}
\end{table}

\begin{table}[h]
\centering
\caption{\textbf{Two ways to place the noise.}
Compressors out of 23 within 1.5$\times$ in the middle layer, with the median error factor in parentheses.}
\label{tab:placement}
\vspace{2pt}
\small
\begin{tabular}{@{}lcccc@{}}
\toprule
 & \multicolumn{2}{c}{noise spread by token norm} & \multicolumn{2}{c}{noise energy per token} \\
\cmidrule(lr){2-3}\cmidrule(lr){4-5}
Model & erasure and noise & size only & erasure and noise & size only \\
\midrule
Qwen3-4B & 20 {\scriptsize(1.07)} & 7 {\scriptsize(1.72)} & 22 {\scriptsize(1.07)} & 9 {\scriptsize(1.68)} \\
Qwen3-8B & 22 {\scriptsize(1.05)} & 8 {\scriptsize(1.85)} & 22 {\scriptsize(1.03)} & 8 {\scriptsize(1.83)} \\
Llama-3.1-8B & 22 {\scriptsize(1.02)} & 7 {\scriptsize(2.89)} & 22 {\scriptsize(1.02)} & 7 {\scriptsize(2.84)} \\
Mistral-7B & 14 {\scriptsize(1.15)} & 12 {\scriptsize(1.48)} & 22 {\scriptsize(1.06)} & 8 {\scriptsize(2.44)} \\
Gemma-2-9B & 23 {\scriptsize(1.04)} & 10 {\scriptsize(1.71)} & 23 {\scriptsize(1.06)} & 9 {\scriptsize(1.64)} \\
\bottomrule
\end{tabular}

\end{table}

\begin{table}[h]
\centering
\caption{\textbf{Scaling a 1-bit state up by 1.3$\times$.}
KL without scaling, and its measured and predicted change on 48 new passages, with 95\% intervals over passages.}
\label{tab:scaling}
\vspace{2pt}
\resizebox{\textwidth}{!}{
\begin{tabular}{@{}l*{3}{ccc}@{}}
\toprule
 & \multicolumn{3}{c}{shallow ($L/4$)} & \multicolumn{3}{c}{middle ($L/2$)} & \multicolumn{3}{c}{deep ($3L/4$)} \\
\cmidrule(lr){2-4}\cmidrule(lr){5-7}\cmidrule(lr){8-10}
Model & KL & measured & predicted & KL & measured & predicted & KL & measured & predicted \\
\midrule
Qwen3-4B & 0.290 & $-$21\% {\scriptsize[$-$24, $-$17]} & $-$22\% & 0.294 & $-$19\% {\scriptsize[$-$20, $-$17]} & $-$17\% & 0.494 & $-$22\% {\scriptsize[$-$25, $-$20]} & $-$24\% \\
Qwen3-8B & 0.198 & $-$11\% {\scriptsize[$-$15, $-$8]} & $-$11\% & 0.241 & $-$18\% {\scriptsize[$-$21, $-$16]} & $-$21\% & 0.410 & $-$24\% {\scriptsize[$-$28, $-$21]} & $-$24\% \\
Llama-3.1-8B & 0.111 & $-$41\% {\scriptsize[$-$43, $-$39]} & $-$41\% & 0.282 & $-$48\% {\scriptsize[$-$50, $-$46]} & $-$47\% & 0.413 & $-$31\% {\scriptsize[$-$34, $-$29]} & $-$32\% \\
Mistral-7B & 0.344 & $+$48\% {\scriptsize[$+$38, $+$58]} & $+$30\% & 0.376 & $-$2\% {\scriptsize[$-$8, $+$4]} & 0\% & 0.378 & $-$24\% {\scriptsize[$-$26, $-$22]} & $-$27\% \\
Gemma-2-9B & 0.660 & $-$61\% {\scriptsize[$-$64, $-$58]} & $-$60\% & 0.311 & $-$40\% {\scriptsize[$-$43, $-$37]} & $-$40\% & 0.432 & $-$38\% {\scriptsize[$-$40, $-$36]} & $-$37\% \\
\bottomrule
\end{tabular}
}
\end{table}

\paragraph{Scaling only the tail.}
We also quantized only the directions beyond 60\% of the variance and kept the rest exact.
The best scale then lies between 1.3 and 1.45 and lowers the KL by 21\% to 44\% in the five models.

\FloatBarrier
\section{More on Open Neurons}
\label{app:gates}

The erased state is rescaled to the norm of the clean state, and the reference noise is matched to it token by token in norm and in angle.
The PCA basis comes from 48 WikiText passages, and the damage is measured on 24 test passages of up to 256 tokens.
A neuron counts as open when its clean gate input is positive.
Restoring a set means that, in every MLP layer after the compressed one, the outputs of these neurons are set to their clean values while attention runs freely.
With $\rho$ the ratio of erasure KL to noise KL, the extra damage that remains is $(\rho_{\text{restored}}-1)/(\rho_{\text{none}}-1)$.

Amplifying the low-variance directions instead of erasing them also does more damage than matched noise, but restoring the open neurons does not remove that excess in general.
The route we describe is specific to erasure.

\begin{table}[h]
\centering
\caption{\textbf{Restoring neurons under strong and mild erasure.}
The second column is the fraction of neurons open for a token.
Erasure/noise is the damage ratio before restoring; the other columns give the extra damage that remains, at 60\% with 95\% intervals over passages.}
\label{tab:gates}
\vspace{2pt}
\small
\begin{tabular}{@{}lc*{2}{cccc}@{}}
\toprule
 & & \multicolumn{4}{c}{PCA keeps 60\% of variance} & \multicolumn{4}{c}{PCA keeps 90\% of variance} \\
\cmidrule(lr){3-6}\cmidrule(lr){7-10}
Model & open & erasure/noise & open & other token & closed & erasure/noise & open & other token & closed \\
\midrule
Qwen3-4B & 19\% & 4.0$\times$ & 22\% {\scriptsize[16, 27]} & 54\% {\scriptsize[48, 61]} & 93\% {\scriptsize[83, 104]} & 1.9$\times$ & 92\% & 74\% & 131\% \\
Qwen3-8B & 21\% & 4.8$\times$ & 22\% {\scriptsize[17, 27]} & 56\% {\scriptsize[49, 66]} & 115\% {\scriptsize[108, 123]} & 2.1$\times$ & 75\% & 91\% & 147\% \\
Llama-3.1-8B & 25\% & 4.5$\times$ & 22\% {\scriptsize[17, 26]} & 60\% {\scriptsize[53, 67]} & 66\% {\scriptsize[62, 70]} & 5.0$\times$ & 18\% & 44\% & 75\% \\
Mistral-7B & 18\% & 6.0$\times$ & 9\% {\scriptsize[5, 13]} & 44\% {\scriptsize[38, 49]} & 78\% {\scriptsize[73, 84]} & 6.3$\times$ & 9\% & 39\% & 100\% \\
Gemma-2-9B & 20\% & 4.5$\times$ & 24\% {\scriptsize[20, 29]} & 53\% {\scriptsize[46, 60]} & 48\% {\scriptsize[43, 52]} & 3.4$\times$ & 35\% & 52\% & 84\% \\
\bottomrule
\end{tabular}

\end{table}

\FloatBarrier
\section{More on Key--Value Caches}
\label{app:kv}

\paragraph{Setup.}
Keys and values are compressed before rotary embedding, in every layer, for all but the first four tokens.
For each layer we fit a PCA basis on 36 WikiText passages and cut it into blocks of 128 components.
A block is rotated by a fixed Hadamard matrix and quantized with Gaussian Lloyd--Max levels at $b\in\{0,\dots,4\}$ bits, with relative errors $D_b=1,\,0.363,\,0.117,\,0.035,\,0.009$.
Bit rates count the payload.
A 16-bit scale per block and token would add 0.125 bits per dimension, and the bases take a fixed amount of memory that does not grow with the context.

\paragraph{Allocation.}
On eight more passages we measure, for each layer and separately for keys and values, the KL caused by erasing the lower half of the blocks and the KL caused by 1-bit quantization.
Divided by the relative error involved, they give the price of erasure and the price $s$ of quantization error; $\kappa$ is their ratio, clipped to $[1.2,4]$.
A block with variance share $v$ costs $s\,v\,D_b$ at $b\ge1$ bits and $\kappa\,s\,v$ at 0 bits.
An exact dynamic program over all blocks of all layers minimizes the total at the given bit rate.
``Neither rule'' is the same procedure with $\kappa=1$.
Fitting the bases and taking all measurements, including those for \cref{tab:alllayers}, takes under three minutes per model on one RTX 5090.

\paragraph{Tasks.}
We evaluate on 256 held-out GSM8K test problems (indices 60--315, disjoint from the 60 development problems) and all 164 HumanEval problems using greedy decoding.
Intervals come from a bootstrap over questions within each model and task, paired where two methods are compared.
At 1.5 bits, using both rules beats penalizing drops alone by 6.5 points [4.0, 9.2] and scaling alone by 7.1 [4.6, 9.4]; at 1 bit, by 9.9 [7.4, 12.5] and 10.2 [7.6, 12.9].
Against neither rule, the gain on GSM8K is 2.5 points [$-$0.8, 5.7] at 1.5 bits and 18.2 [14.5, 22.0] at 1 bit; on HumanEval it is 22.0 [17.7, 26.2] and 23.0 [19.7, 26.4].
Without Llama-3.1-8B on HumanEval, the pooled gain is 4.6 [1.8, 7.3] at 1.5 bits and 20.8 [17.8, 23.7] at 1 bit.

\paragraph{Pricing every block.}
The erasure--noise model assigns a cost to any block, bit count, and scale: with $E$ the KL of erasing the block and $N$ that of noise with the block's own energy, $E\,(1-g(1-D_b))^2+N\,g^2D_b(1-D_b)$.
\Cref{tab:finer} uses this per-block objective to optimize bits and scales jointly.
KL drops further, while task accuracy differs from the two simple rules by $-0.4$ and $-1.3$ points, within the uncertainty.

\begin{table}[h]
\centering
\caption{\textbf{Finer allocation lowers KL but not the number of wrong answers.}
KL on 32 WikiText passages; accuracy in \% over the 1{,}260 questions of \cref{tab:tasks}.}
\label{tab:finer}
\vspace{2pt}
\small
\begin{tabular}{@{}lcccc@{}}
\toprule
 & \multicolumn{3}{c}{KL} & accuracy \\
\cmidrule(lr){2-4}
Allocation & Qwen3-4B & Llama-3.1-8B & Mistral-7B & three LLMs \\
\midrule
\multicolumn{5}{@{}l}{\emph{1.5 bits per dimension}} \\
\quad penalize drops & 0.088 & 0.060 & 0.055 & 56.5 \\
\quad both rules & 0.079 & 0.036 & 0.035 & 63.0 \\
\quad noise cost only, values scaled up & 0.075 & 0.035 & 0.032 & 57.9 \\
\quad law per block, all gains & 0.069 & 0.031 & 0.030 & 62.6 \\
\midrule
\multicolumn{5}{@{}l}{\emph{1 bit per dimension}} \\
\quad penalize drops & 0.192 & 0.159 & 0.183 & 38.5 \\
\quad both rules & 0.150 & 0.081 & 0.086 & 48.4 \\
\quad noise cost only, values scaled up & 0.165 & 0.088 & 0.087 & 43.0 \\
\quad law per block, all gains & 0.141 & 0.076 & 0.080 & 47.1 \\
\bottomrule
\end{tabular}

\end{table}

\paragraph{Comparison with external allocators.}
On the development split (the first 60 GSM8K and 50 HumanEval problems), \cref{tab:rescue} compares Rule~1 alone against external low-bit and bit--rank allocators at 1.5 bits.

\begin{table}[h]
\centering
\caption{\textbf{Penalizing dropped blocks against other allocators at 1.5 bits.}
RHT: the same bits everywhere after a random rotation.
COBRA-M and COBRA-S: our implementations of joint bit--rank allocation per head in the style of KV-COBRA \citep{ha2026kvcobra}, minimizing squared error or sensitivity-weighted error.
NoZero: at least 1 bit per block.
Curv($\kappa{=}1$): no penalty on dropped blocks.
CurvAlloc: Rule 1.
Left: KL, with perplexity or the share of dropped blocks in parentheses.
Right: accuracy on GSM8K / HumanEval in \%.}
\label{tab:rescue}
\vspace{2pt}
\resizebox{\textwidth}{!}{
\begin{tabular}{@{}lcccccc@{\;\;\;\;}ccccccc@{}}
\toprule
& \multicolumn{6}{c}{\textbf{All-Layer $1.50$ b/d KV WikiText-2 (KL $\downarrow$, PPL, 0b\%)}} & \multicolumn{7}{c}{\textbf{Live All-Layer $1.50$ b/d KV \texttt{GSM8K-60} / \texttt{HumanEval-50} (\%)}} \\
\cmidrule(lr){2-7}\cmidrule(lr){8-14}
\textbf{Model ($L$)} & \textbf{RHT} & \textbf{COBRA-M} & \textbf{COBRA-S} & \textbf{NoZero} & \textbf{Curv($\kappa{=}1$)} & \textbf{CurvAlloc} & \textbf{BF16} & \textbf{COBRA-M} & \textbf{COBRA-S} & \textbf{RHT} & \textbf{NoZero} & \textbf{Curv($\kappa{=}1$)} & \textbf{CurvAlloc} \\
\midrule
\texttt{Qwen3-4B} (36L)     & .450 {\scriptsize(28.2)} & 6.77 {\scriptsize(50\%)} & .711 {\scriptsize(37\%)} & .123 {\scriptsize(22.6)} & .088 {\scriptsize(35\%)} & \textbf{.087} {\scriptsize(22.7, 18\%)} & 90.0 / 82.0 & 0 / 0 & 35.0 / 20.0 & 53.3 / 62.0 & 78.3 / 76.0 & \textbf{83.3} / 64.0 & 80.0 / \textbf{78.0} \\
\texttt{Llama-3.1-8B} (32L) & .445 {\scriptsize(17.6)} & 3.38 {\scriptsize(45\%)} & .604 {\scriptsize(35\%)} & .081 {\scriptsize(12.2)} & .063 {\scriptsize(33\%)} & \textbf{.061} {\scriptsize(12.0, 16\%)} & 80.0 / 78.0 & 0 / 0 & 10.0 / 0.0  &  5.0 / 8.0  & 75.0 / \textbf{42.0} & 71.7 / 10.0 & \textbf{76.7} / 36.0 \\
\texttt{Mistral-7B} (32L)   & .344 {\scriptsize(13.7)} & 4.95 {\scriptsize(43\%)} & .552 {\scriptsize(35\%)} & .112 {\scriptsize(10.7)} & .068 {\scriptsize(35\%)} & \textbf{.058} {\scriptsize(10.1, 26\%)} & 63.3 / 58.0 & 0 / 0 & 16.7 / 0.0  & 10.0 / 4.0  & 38.3 / 24.0 & 45.0 / 24.0 & \textbf{51.7} / \textbf{34.0} \\
\midrule
\textbf{Geomean / Mean}     & .410 {\scriptsize(18.9)} & 4.84 {\scriptsize(46\%)} & .619 {\scriptsize(36\%)} & .104 {\scriptsize(14.3)} & .072 {\scriptsize(34\%)} & \textbf{.067} {\scriptsize(14.0, 20\%)} & 77.8 / 72.7 & 0 / 0 & 20.6 / 6.7  & 22.8 / 24.7 & 63.9 / 47.3 & 66.7 / 32.7 & \textbf{69.4} / \textbf{49.3} \\
\bottomrule
\end{tabular}
}
\end{table}

\paragraph{Multi-layer additivity.}
\Cref{tab:alllayers} compares the erasure--noise cost summed over all blocks and layers against the measured KL of the full compressed cache.
Single-layer costs $E$ and $N$ are measured on the eight calibration passages for three block groups (the first block, blocks two to four, and the remainder); we subtract rounding KL and apportion each group's cost across blocks by variance.
Evaluated on 32 held-out passages, the control uses $N$ times the block's relative error (the same single-layer measurements without separating erasure from noise).
Because the 27 allocations per model share calibration measurements and test text, we also check the 54 allocations not chosen by the erasure--noise model itself: 46 of 54 still lie within $1.5\times$ (versus 38 of 54 for the control), with average rank correlations of 0.77 and 0.19.

\begin{table}[h]
\centering
\caption{\textbf{Multi-layer additivity on full caches.}
KL with keys and values of all layers compressed.
E+N and size are the additive forecasts of the erasure--noise model and of the error-size control divided by the measured KL (1.00 is exact).}
\label{tab:alllayers}
\vspace{2pt}
\small
\begin{tabular}{@{}l*{3}{ccc}@{}}
\toprule
 & \multicolumn{3}{c}{Qwen3-4B} & \multicolumn{3}{c}{Llama-3.1-8B} & \multicolumn{3}{c}{Mistral-7B} \\
\cmidrule(lr){2-4}\cmidrule(lr){5-7}\cmidrule(lr){8-10}
Allocation & KL & E+N & size & KL & E+N & size & KL & E+N & size \\
\midrule
\multicolumn{10}{@{}l}{\emph{2 bits per dimension}} \\
\quad at least 1 bit & 0.049 & 1.04 & 0.90 & 0.027 & 0.91 & 0.74 & 0.028 & 0.86 & 0.72 \\
\quad penalize drops & 0.046 & 1.04 & 0.92 & 0.025 & 0.93 & 0.76 & 0.022 & 0.92 & 0.80 \\
\quad noise cost only & 0.042 & 1.08 & 0.90 & 0.022 & 0.93 & 0.78 & 0.017 & 1.06 & 0.92 \\
\quad law per block & 0.040 & 1.07 & 0.97 & 0.020 & 0.95 & 0.87 & 0.017 & 1.08 & 0.98 \\
\quad both rules & 0.043 & 1.14 & 1.09 & 0.019 & 1.20 & 1.18 & 0.018 & 1.13 & 1.11 \\
\quad noise cost only, values scaled up & 0.041 & 1.11 & 0.98 & 0.018 & 1.13 & 1.02 & 0.016 & 1.16 & 1.08 \\
\quad law per block, values scaled up & 0.039 & 1.10 & 1.05 & 0.016 & 1.14 & 1.12 & 0.015 & 1.16 & 1.13 \\
\quad law per layer, all gains & 0.041 & 1.10 & 1.07 & 0.017 & 1.18 & 1.16 & 0.017 & 1.09 & 1.04 \\
\quad law per block, all gains & 0.039 & 1.03 & 1.00 & 0.016 & 1.10 & 1.09 & 0.014 & 1.18 & 1.15 \\
\midrule
\multicolumn{10}{@{}l}{\emph{1.5 bits per dimension}} \\
\quad at least 1 bit & 0.121 & 0.99 & 0.76 & 0.082 & 0.65 & 0.47 & 0.104 & 0.57 & 0.41 \\
\quad penalize drops & 0.088 & 1.04 & 0.83 & 0.060 & 0.74 & 0.54 & 0.055 & 0.71 & 0.55 \\
\quad noise cost only & 0.083 & 1.08 & 0.79 & 0.053 & 0.78 & 0.56 & 0.043 & 0.85 & 0.63 \\
\quad law per block & 0.074 & 1.09 & 0.92 & 0.043 & 0.86 & 0.72 & 0.039 & 0.86 & 0.72 \\
\quad both rules & 0.079 & 1.19 & 1.08 & 0.036 & 1.19 & 1.12 & 0.035 & 1.08 & 1.01 \\
\quad noise cost only, values scaled up & 0.075 & 1.20 & 0.95 & 0.035 & 1.15 & 0.94 & 0.032 & 1.10 & 0.91 \\
\quad law per block, values scaled up & 0.075 & 1.09 & 0.99 & 0.032 & 1.16 & 1.09 & 0.030 & 1.11 & 1.04 \\
\quad law per layer, all gains & 0.072 & 1.15 & 1.07 & 0.033 & 1.12 & 1.04 & 0.038 & 0.91 & 0.81 \\
\quad law per block, all gains & 0.069 & 1.09 & 1.01 & 0.031 & 1.08 & 1.04 & 0.030 & 1.04 & 0.99 \\
\midrule
\multicolumn{10}{@{}l}{\emph{1 bit per dimension}} \\
\quad at least 1 bit & 1.031 & 1.04 & 0.50 & 1.048 & 0.35 & 0.20 & 0.741 & 1.15 & 0.38 \\
\quad penalize drops & 0.192 & 0.98 & 0.71 & 0.159 & 0.55 & 0.38 & 0.183 & 0.48 & 0.33 \\
\quad noise cost only & 0.190 & 1.08 & 0.64 & 0.152 & 0.59 & 0.35 & 0.157 & 0.54 & 0.33 \\
\quad law per block & 0.170 & 1.00 & 0.76 & 0.126 & 0.63 & 0.45 & 0.129 & 0.59 & 0.42 \\
\quad both rules & 0.150 & 1.28 & 1.08 & 0.081 & 1.06 & 0.91 & 0.086 & 0.98 & 0.83 \\
\quad noise cost only, values scaled up & 0.165 & 1.26 & 0.82 & 0.088 & 1.00 & 0.70 & 0.087 & 0.93 & 0.65 \\
\quad law per block, values scaled up & 0.145 & 1.20 & 1.01 & 0.076 & 1.04 & 0.88 & 0.073 & 1.02 & 0.85 \\
\quad law per layer, all gains & 0.157 & 1.08 & 0.92 & 0.086 & 0.90 & 0.74 & 0.124 & 0.65 & 0.49 \\
\quad law per block, all gains & 0.141 & 1.10 & 0.95 & 0.076 & 0.92 & 0.80 & 0.080 & 0.86 & 0.73 \\
\bottomrule
\end{tabular}

\end{table}

\FloatBarrier
\section{Supporting Measurements}
\label{app:support}

\paragraph{Erasure against matched noise in 19 models.}
\Cref{tab:19models} repeats the comparison of erasure and noise for the low-variance directions of the middle layer, on 12 WikiText passages with three noise seeds.
The erased state is rescaled to the clean norm, and the noise is matched token by token in norm and in angle to the clean state.

\begin{table}[h]
\centering
\caption{\textbf{Erasure does more damage than matched noise in 19 language models.}
PCA keeps 60\% of the variance; rank is the number of components this takes.
Ratio of the two KL divergences, with 95\% intervals over passages.}
\label{tab:19models}
\vspace{2pt}
\small
\begin{tabular}{@{}lccc@{\qquad}lccc@{}}
\toprule
Model & $H$ & rank & erasure/noise & Model & $H$ & rank & erasure/noise \\
\midrule
gemma2-2b & 2304 & 194 & 4.68$\times$ {\scriptsize[4.34,4.99]} & qwen25-3b & 2048 & 152 & 3.62$\times$ {\scriptsize[3.20,4.22]} \\
gemma2-9b & 3584 & 402 & 4.40$\times$ {\scriptsize[3.98,4.84]} & qwen25-7b & 3584 & 375 & 2.54$\times$ {\scriptsize[2.11,3.11]} \\
llama31-8b & 4096 & 877 & 4.54$\times$ {\scriptsize[3.87,5.49]} & qwen3-0p6b & 1024 & 102 & 3.69$\times$ {\scriptsize[3.29,4.06]} \\
llama32-1b & 2048 & 248 & 3.81$\times$ {\scriptsize[3.41,4.31]} & qwen3-14b & 5120 & 405 & 5.18$\times$ {\scriptsize[4.42,6.08]} \\
llama32-3b & 3072 & 380 & 5.74$\times$ {\scriptsize[5.03,6.56]} & qwen3-1p7b & 2048 & 258 & 3.72$\times$ {\scriptsize[3.13,4.36]} \\
mistral-7b & 4096 & 821 & 7.65$\times$ {\scriptsize[6.42,9.33]} & qwen3-4b & 2560 & 232 & 3.23$\times$ {\scriptsize[2.80,3.60]} \\
phi35-mini & 3072 & 521 & 4.07$\times$ {\scriptsize[3.46,4.97]} & qwen3-8b & 4096 & 373 & 4.41$\times$ {\scriptsize[3.56,5.30]} \\
qwen25-0p5b & 896 & 87 & 3.32$\times$ {\scriptsize[2.93,3.74]} & smollm2-1p7b & 2048 & 255 & 4.09$\times$ {\scriptsize[3.32,4.98]} \\
qwen25-14b & 5120 & 428 & 2.24$\times$ {\scriptsize[1.89,3.06]} & smollm2-360m & 960 & 78 & 2.84$\times$ {\scriptsize[2.52,3.18]} \\
qwen25-1p5b & 1536 & 125 & 4.24$\times$ {\scriptsize[3.88,4.65]} &  & & &  \\
\bottomrule
\end{tabular}

\end{table}

\paragraph{A local view.}
For a small perturbation $\delta$ of the hidden states, the KL divergence at token $t$ is, to second order,
\[
Q_t(\delta)=\tfrac12\,\delta^\top F_t\,\delta=\tfrac12\Var_{v\sim p_t}(\dot z_v),
\]
where $p_t$ is the clean next-token distribution, $\dot z$ is the directional derivative of the logits along $\delta$, and $F_t$ is the Fisher matrix pulled back to the hidden states.
Second derivatives of the network cancel, because the two terms that contain them are both averages over $p_t$.
A forward-mode derivative therefore gives $Q_t$ exactly.

The Fisher matrix depends on the input, so two errors with the same covariance can differ in $Q$.
We split the difference between erasure and matched noise into three parts.
Random signs on the token positions remove the interaction between tokens.
Drawing the perturbation of each position from another random position also removes its alignment with the local curvature, and leaves only second-moment statistics.
\Cref{tab:curvature} shows that statistics explain almost nothing.
Erasure hurts because it is aligned with the curvature at its own token, and because the errors of different tokens add up.
In Mistral-7B a few tokens with very large activations dominate the raw average; without the top 1\% it agrees with the other models.

\begin{table}[h]
\centering
\caption{\textbf{Where the second-order gap between erasure and matched noise comes from.}
Shares of the gap due to second-moment statistics, alignment with the curvature at the same token, and interaction across tokens.
Signed shares can exceed 100\%.}
\label{tab:curvature}
\vspace{2pt}
\small
\begin{tabular}{@{}lccccccc@{}}
\toprule
 & & \multicolumn{3}{c}{all tokens} & \multicolumn{3}{c}{without the top 1\% of input norms} \\
\cmidrule(lr){3-5}\cmidrule(lr){6-8}
Model & $R^2$ & statistics & alignment & across tokens & statistics & alignment & across tokens \\
\midrule
Qwen3-4B & 0.60 & $+2.0\%$ & $+79.0\%$ & $+19.0\%$ & $+2.1\%$ & $+79.2\%$ & $+18.8\%$ \\
 & 0.90 & $+0.5\%$ & $+91.6\%$ & $+7.9\%$ & $+0.5\%$ & $+91.4\%$ & $+8.1\%$ \\
Qwen3-8B & 0.60 & $+1.4\%$ & $+60.7\%$ & $+37.9\%$ & $+1.4\%$ & $+60.3\%$ & $+38.3\%$ \\
 & 0.90 & $-6.8\%$ & $+58.9\%$ & $+47.9\%$ & $-6.8\%$ & $+57.6\%$ & $+49.3\%$ \\
Llama-3.1-8B & 0.60 & $+2.9\%$ & $+60.4\%$ & $+36.7\%$ & $+2.9\%$ & $+60.2\%$ & $+36.8\%$ \\
 & 0.90 & $-3.7\%$ & $+53.6\%$ & $+50.1\%$ & $-3.7\%$ & $+53.5\%$ & $+50.2\%$ \\
Mistral-7B & 0.60 & $+267.2\%$ & $-201.3\%$ & $+34.2\%$ & $-2.0\%$ & $+57.4\%$ & $+44.6\%$ \\
 & 0.90 & $+651.2\%$ & $-607.9\%$ & $+56.7\%$ & $-4.7\%$ & $+45.3\%$ & $+59.4\%$ \\
Gemma-2-9B & 0.60 & $+1.1\%$ & $+96.9\%$ & $+2.0\%$ & $+0.6\%$ & $+93.3\%$ & $+6.2\%$ \\
 & 0.90 & $+7.1\%$ & $+40.5\%$ & $+52.4\%$ & $+7.9\%$ & $+39.1\%$ & $+53.0\%$ \\
\bottomrule
\end{tabular}

\end{table}

\paragraph{Equal bits.}
\Cref{tab:klt} compares allocations at the same bit rate in the middle layer.
Water-filling assigns bits to principal components so as to minimize squared error and drops many of them at 1 to 2 bits.
It tends to lead at 1 to 2 bits; in Llama-3.1-8B uniform quantization after a rotation leads at every rate.
From 3 bits on, uniform quantization is better throughout.
Spending the same bits on a few exact components is the worst choice throughout.

\begin{table}[h]
\centering
\caption{\textbf{Quantization, water-filling and PCA at equal bits.}
KL with the explained variance in parentheses.
RHT-Unif: uniform bits after a random rotation. KLT-WF0: water-filling. KLT-WF1: water-filling with at least 1 bit. Eq-bit PCA: 16-bit principal components.}
\label{tab:klt}
\vspace{2pt}
\footnotesize
\begin{tabular}{@{}lcccccc@{}}
\toprule
\textbf{Model} & $b$ (b/d) & \textbf{WF0 0-bit dims} & \textbf{RHT-Unif} & \textbf{KLT-WF0 ($b_k{\ge}0$)} & \textbf{KLT-WF1 ($b_k{\ge}1$)} & \textbf{Eq-bit PCA+NM} \\
\midrule
\texttt{Qwen3-4B} & 1.0 & 47.6\% & 0.3129 (0.595) & \textbf{0.1671} (0.821) & 0.5985 (0.573) & 1.1842 \\
\texttt{Qwen3-4B} & 1.5 & 29.0\% & 0.1780 (0.732) & \textbf{0.0991} (0.887) & 0.1072 (0.879) & 0.8063 \\
\texttt{Qwen3-4B} & 2.0 & 14.6\% & 0.0779 (0.868) & \textbf{0.0647} (0.927) & 0.0655 (0.927) & 0.6321 \\
\texttt{Qwen3-4B} & 3.0 & 0.5\%  & \textbf{0.0326} (0.961) & 0.0357 (0.970) & 0.0356 (0.970) & 0.3950 \\
\texttt{Qwen3-4B} & 4.0 & 0.0\%  & \textbf{0.0146} (0.989) & 0.0239 (0.987) & 0.0239 (0.987) & 0.2660 \\
\midrule
\texttt{Qwen3-8B} & 1.0 & 48.2\% & 0.2204 (0.586) & \textbf{0.1203} (0.796) & 0.4320 (0.550) & 0.9292 \\
\texttt{Qwen3-8B} & 1.5 & 30.6\% & 0.1113 (0.725) & \textbf{0.0719} (0.863) & 0.0779 (0.859) & 0.6716 \\
\texttt{Qwen3-8B} & 2.0 & 17.1\% & \textbf{0.0469} (0.865) & 0.0491 (0.905) & 0.0489 (0.907) & 0.4911 \\
\texttt{Qwen3-8B} & 3.0 & 0.9\%  & \textbf{0.0152} (0.960) & 0.0246 (0.954) & 0.0245 (0.954) & 0.2986 \\
\texttt{Qwen3-8B} & 4.0 & 0.0\%  & \textbf{0.0056} (0.989) & 0.0148 (0.976) & 0.0148 (0.976) & 0.1924 \\
\midrule
\texttt{Llama-3.1-8B} & 1.0 & 46.8\% & \textbf{0.3346} (0.580) & 0.3397 (0.677) & 0.6876 (0.501) & 1.5706 \\
\texttt{Llama-3.1-8B} & 1.5 & 29.7\% & \textbf{0.1396} (0.722) & 0.1957 (0.768) & 0.1769 (0.775) & 1.2317 \\
\texttt{Llama-3.1-8B} & 2.0 & 16.5\% & \textbf{0.0416} (0.864) & 0.1176 (0.830) & 0.1102 (0.836) & 1.0310 \\
\texttt{Llama-3.1-8B} & 3.0 & 0.9\%  & \textbf{0.0093} (0.960) & 0.0485 (0.907) & 0.0483 (0.907) & 0.7647 \\
\texttt{Llama-3.1-8B} & 4.0 & 0.0\%  & \textbf{0.0026} (0.989) & 0.0238 (0.945) & 0.0238 (0.945) & 0.5846 \\
\midrule
\texttt{Mistral-7B} & 1.0 & 46.1\% & 0.2165 (0.582) & \textbf{0.1982} (0.689) & 0.8117 (0.510) & 1.4509 \\
\texttt{Mistral-7B} & 1.5 & 28.3\% & 0.1712 (0.724) & \textbf{0.1057} (0.780) & 0.1189 (0.788) & 0.9952 \\
\texttt{Mistral-7B} & 2.0 & 14.8\% & 0.0733 (0.865) & \textbf{0.0638} (0.842) & 0.0669 (0.849) & 0.7458 \\
\texttt{Mistral-7B} & 3.0 & 0.1\%  & \textbf{0.0245} (0.960) & 0.0250 (0.918) & 0.0249 (0.918) & 0.5305 \\
\texttt{Mistral-7B} & 4.0 & 0.0\%  & \textbf{0.0099} (0.989) & 0.0116 (0.954) & 0.0116 (0.954) & 0.3875 \\
\midrule
\texttt{Gemma-2-9B} & 1.0 & 46.7\% & 0.3542 (0.594) & \textbf{0.1665} (0.777) & 0.7146 (0.560) & 1.0368 \\
\texttt{Gemma-2-9B} & 1.5 & 28.9\% & 0.1846 (0.731) & \textbf{0.0926} (0.849) & 0.1005 (0.851) & 0.6860 \\
\texttt{Gemma-2-9B} & 2.0 & 15.3\% & 0.0623 (0.869) & \textbf{0.0576} (0.896) & 0.0601 (0.900) & 0.5119 \\
\texttt{Gemma-2-9B} & 3.0 & 0.1\%  & \textbf{0.0149} (0.961) & 0.0229 (0.951) & 0.0228 (0.951) & 0.3429 \\
\texttt{Gemma-2-9B} & 4.0 & 0.0\%  & \textbf{0.0056} (0.989) & 0.0103 (0.975) & 0.0103 (0.975) & 0.2522 \\
\bottomrule
\end{tabular}

\end{table}

\paragraph{Generation.}
\Cref{tab:downstream} shows what the gap means for generation.
At a target of 60\% explained variance, PCA fitted on the same task keeps most of its accuracy on multiple-choice questions, where a single token decides.
On GSM8K and HumanEval, where hundreds of tokens build on each other, it falls to 2 to 7\%, while quantization and random projection keep much more.
On these texts the explained variance PCA reaches is also below the target.
Raising its rank until it matches the quantizer on clean sequences does not close the gap: averaged over the four models, PCA then solves 5\% of GSM8K and 14\% of HumanEval, against 70\% and 67\%.

\begin{table}[h]
\centering
\caption{\textbf{Low rank fails when the model has to generate.}
Accuracy in \%, with the measured explained variance in parentheses.
Quant-g16: a uniform quantizer tuned to the same explained variance. Gauss: Gaussian noise. Rand.\ Orth.: random projection. In-Dom PCA: PCA fitted on the training split of the same task. TF KL: KL on clean sequences. Div.\ step: median step at which the output first differs.}
\label{tab:downstream}
\vspace{2pt}
\resizebox{\textwidth}{!}{
\begin{tabular}{@{}l@{\;\;}lcccccccc@{}}
\toprule
\textbf{Model} & \textbf{Task ($r_{\mathrm{PCA}}/H$)} & \textbf{Clean} & \textbf{Quant-g16} & \textbf{Gauss} & \textbf{Rand.\ Orth.} & \textbf{In-Dom PCA+NM} & \textbf{WikiText PCA} & \textbf{TF KL} (Q / PCA) & \textbf{Div.\ step} (Q / PCA) \\
\midrule
\multirow{3}{*}{\texttt{Qwen3-4B}}
  & ARC-C-300 (6.1\%)    & 87.7 & 74.3 {\scriptsize(0.60)} & 84.0 {\scriptsize(0.60)} & 68.0 {\scriptsize(0.57)} & 76.7 {\scriptsize(0.53)} & 24.3 {\scriptsize(0.18)} & --- & --- \\
  & GSM8K-60 (2.9\%)     & 91.7 & 60.0 {\scriptsize(0.58)} & 83.3 {\scriptsize(0.58)} & 68.3 {\scriptsize(0.53)} & \textbf{6.7} {\scriptsize(0.17)} & 0.0 {\scriptsize(0.12)} & 0.150 / \textbf{4.442} & 2.0 / 3.0 \\
  & HumanEval-50 (4.1\%) & 80.0 & 76.0 {\scriptsize(0.58)} & 78.0 {\scriptsize(0.59)} & 70.0 {\scriptsize(0.54)} & \textbf{6.0} {\scriptsize(0.35)} & 0.0 {\scriptsize(0.08)} & 0.195 / \textbf{1.043} & 26.5 / 3.0 \\
\midrule
\multirow{3}{*}{\texttt{Llama-3.1-8B}}
  & ARC-C-300 (5.4\%)    & 81.0 & 78.3 {\scriptsize(0.60)} & 80.3 {\scriptsize(0.60)} & 57.3 {\scriptsize(0.57)} & 76.0 {\scriptsize(0.51)} & 24.3 {\scriptsize(0.06)} & --- & --- \\
  & GSM8K-60 (2.8\%)     & 78.3 & 78.3 {\scriptsize(0.62)} & 76.7 {\scriptsize(0.61)} & 58.3 {\scriptsize(0.48)} & \textbf{1.7} {\scriptsize(0.04)} & 1.7 {\scriptsize(-0.08)} & 0.032 / \textbf{2.577} & 13.5 / 3.0 \\
  & HumanEval-50 (3.7\%) & 78.0 & 70.0 {\scriptsize(0.61)} & 80.0 {\scriptsize(0.60)} & 42.0 {\scriptsize(0.52)} & \textbf{6.0} {\scriptsize(0.40)} & 0.0 {\scriptsize(-0.06)} & 0.016 / \textbf{1.779} & 41.5 / 3.0 \\
\midrule
\multirow{3}{*}{\texttt{Mistral-7B}}
  & ARC-C-300 (5.1\%)    & 79.0 & 78.3 {\scriptsize(0.60)} & 76.3 {\scriptsize(0.60)} & 76.7 {\scriptsize(0.56)} & 76.3 {\scriptsize(0.49)} & 44.3 {\scriptsize(-0.01)} & --- & --- \\
  & GSM8K-60 (3.3\%)     & 60.0 & 48.3 {\scriptsize(0.60)} & 46.7 {\scriptsize(0.59)} & 31.7 {\scriptsize(0.50)} & \textbf{5.0} {\scriptsize(0.18)} & 3.3 {\scriptsize(-0.09)} & 0.143 / \textbf{2.987} & 4.0 / 3.0 \\
  & HumanEval-50 (4.1\%) & 60.0 & 52.0 {\scriptsize(0.61)} & 52.0 {\scriptsize(0.61)} & 34.0 {\scriptsize(0.55)} & \textbf{2.0} {\scriptsize(0.37)} & 0.0 {\scriptsize(0.04)} & 0.118 / \textbf{1.861} & 2.0 / 1.0 \\
\midrule
\multirow{3}{*}{\texttt{Gemma-2-9B}}
  & ARC-C-300 (5.7\%)    & 89.3 & 90.0 {\scriptsize(0.60)} & 89.7 {\scriptsize(0.60)} & 88.7 {\scriptsize(0.58)} & 85.0 {\scriptsize(0.52)} & 25.3 {\scriptsize(0.00)} & --- & --- \\
  & GSM8K-60 (3.2\%)     & 88.3 & 86.7 {\scriptsize(0.61)} & 90.0 {\scriptsize(0.63)} & 81.7 {\scriptsize(0.51)} & \textbf{5.0} {\scriptsize(-0.06)} & 0.0 {\scriptsize(0.00)} & 0.040 / \textbf{2.745} & 20.5 / 1.0 \\
  & HumanEval-50 (4.1\%) & 68.0 & 70.0 {\scriptsize(0.61)} & 72.0 {\scriptsize(0.63)} & 68.0 {\scriptsize(0.54)} & \textbf{4.0} {\scriptsize(0.35)} & 0.0 {\scriptsize(-0.04)} & 0.008 / \textbf{2.590} & 160.0 / 3.0 \\
\bottomrule
\end{tabular}
}
\end{table}

\end{document}